# CADS-Eval: A Quality Evaluation Framework for Chinese Ambient Digital Scribing

Jichao Xiong, Shuqing Luo, Feng Zheng, Liping Ding, Man Tian, Hong Zhang, Chunxia Gu, Hongfeng Guo, Kun Fang, Aonan Su, Zhen Liu, Jun Zhou, and Chong Xue

***Abstract*—Considering Chinese linguistic features and clinical documentation standards, this study proposes a novel multidimensional evaluation framework for Ambient Digital Scribing (ADS) in real-world Chinese clinical settings. It establishes a clinical text-oriented indicator system and adopts a defect-oriented quantitative deduction model to define error types and severity, enabling fine-grained, interpretable assessment beyond traditional scoring. Based on 200 de-identified multidisciplinary outpatient doctor–patient recordings, medical records generated by the Trizen ADS model were evaluated with expert annotations. Covering comprehension, hallucination, fact consistency, completeness, coherence, terminology standardization and other core dimensions, the 15-indicator framework achieves high agreement between automated and expert evaluations, with a Pearson correlation coefficient of 0.9805 and low MAE. Multidimensional radar visualization verifies its strength in structural consistency detection and sensitivity to complex clinical narratives. Unlike BLEU and ROUGE, this method better reflects clinical reasoning and factual correctness. Overall, this work provides a standardized, interpretable, clinically aligned evaluation paradigm for ADS and practical references for real-world medical large language model assessment.**

## I. INTRODUCTION

BREAKTHROUGHS in deep learning, large-scale parallel computing, and self-attention mechanisms have enabled training and inference on massive datasets, laying the technical foundation for the development of large language models (LLMs). These models demonstrate strong representation learning and generalization capabilities and have increasingly influenced the field of medical artificial intelligence, particularly in applications such as medical text generation, information extraction, and clinical decision support. As a core component of clinical practice, the quality of Electronic Medical Record (EMR) documentation directly affects clinical efficiency and patient safety. Although the adoption of EMR systems has improved healthcare informatization, the documentation burden on clinicians remains substantial. This burden may contribute to professional burnout and reduce time available for doctor–patient communication, potentially affecting the quality of care. Against this background, Ambient Digital Scribing (ADS) has emerged as a promising approach [1–3]. Unlike traditional template-based documentation systems, ADS is designed for real-world clinical environments. By leveraging multimodal data sources—including speech, examination results, and historical medical records—it aims to generate clinically structured documentation with reduced manual input, thereby alleviating part of the documentation workload and supporting more natural clinical workflows. Despite the technological advances enabled by generative AI, the lack of an objective and stable evaluation framework tailored to Chinese clinical text remains a key challenge for the development and deployment of ADS systems [4, 5]. First, concerns persist regarding clinical safety and accuracy of generated content. For example, Taylor N. Anderson et al. reported variability in the accuracy of ADS-generated medical records across platforms, with non-negligible error rates (approximately 26%) that may introduce clinical risks [6]. Erin Palm et al. conducted a double-blind evaluation based on the revised PDQI-9 framework and found that while AI-generated records performed well in organization and completeness, they exhibited higher rates of hallucination and slightly lower overall accuracy compared with physician-authored records [7]. These findings suggest that technical performance does not necessarily translate directly into clinical reliability. Second, there is currently no widely accepted, standardized evaluation framework applicable across different ADS systems and clinical scenarios. Haoyuan Wang et al. proposed the SCRIBE evaluation framework, covering the lifecycle of ADS systems and identifying potential risks related to factual accuracy and bias [8]. Suhail D et al. categorized evaluation approaches into model

Received April, 2026. This work was supported in part by Changzhou Social Development Science and Technology Support Project (CE20255003).

Jichao Xiong, Shuqing Luo, Chunxia Gu, Hongfeng Guo, and Chong Xue are with Hangzhou Trizen Medical Technology Co., Ltd., Hangzhou 310057, China.

Feng Zheng and Jun Zhou are with The First People's Hospital of Changzhou, Changzhou 213003, China.

Liping Ding and Aonan Su are with Zhejiang Provincial People's Hospital, Hangzhou 310014, China.

Man Tian is with Children's Hospital of Nanjing Medical University, Nanjing 210008, China.

Hong Zhang and Zhen Liu are with Guang'anmen Hospital, China Academy of Chinese Medical Sciences, Beijing 100053, China.

Kun Fang is with Huashan Hospital Affiliated to Fudan University, Shanghai 200040, China.

Jichao Xiong, Shuqing Luo, Feng Zheng, Liping Ding, Man Tian and Hong Zhang are co-first authors with equal contributions.

Corresponding authors: Zhen Liu, Email: doctorliuzhen@126.com; Jun Zhou, Email: zhouyfan@126.com; Chong Xue, Email: johnx@trizen.ai

performance, documentation efficiency, physician experience, and patient experience, and introduced the Automated Clinical Document Quality Index (ACDQI), though its validation and practical applicability remain limited [9]. Xing Qian et al. further noted that evaluation methodologies for medical LLMs are still evolving, particularly in the context of heterogeneous, multi-scenario clinical data, and that unified standards for Chinese clinical settings are still lacking [10]. In addition, widely used text generation metrics such as BLEU and ROUGE are primarily developed for English corpora and rely on explicit word boundaries. These characteristics limit their applicability to Chinese medical text, where word segmentation is required and domain-specific terminology is prevalent. As a result, n-gram-based matching methods may have limited ability to capture nuanced semantic differences and factual relationships in clinical narratives, making them less suitable for evaluating factual consistency and clinical reasoning in Chinese medical records.

To address these challenges, this study proposes a multidimensional evaluation framework and a defect-oriented quantitative scoring model for Chinese medical record generation. A multiple linear regression model is employed to estimate the contributions of different evaluation dimensions and assign weights accordingly. Based on predefined “defect type–severity” criteria, score deductions are applied to quantify quality deficiencies in a structured and interpretable manner. Comparative experiments show strong consistency between the proposed DeepSeek V3.1-based automated evaluation framework and expert assessments at both field and dimension levels. Compared with traditional text similarity metrics, the proposed method provides a more structured and clinically relevant evaluation perspective, offering a practical basis for analyzing and improving ADS systems and supporting standardized evaluation of medical LLMs.

## II. Multidimensional Evaluation Framework

Given the limitations of existing evaluation metrics in capturing deviations in medical logic and factual details in Chinese medical record generation, this study draws on the revised PDQI-9 scale developed at Stanford University [7] and the SCRIBE evaluation framework proposed by Duke University [8]. In addition, the framework is informed by the Basic Standards for Medical Record Writing. Based on these references, a multidimensional quality evaluation system for Chinese ADS is constructed. The proposed system includes four major categories—content accuracy, clinical professionalism, logical coherence and expression, and safety and ethics—comprising a total of 15 sub-dimensions (see Table 1).

### *A. Multidimensional Evaluation Framework*

To better align with the characteristics of Chinese medical documentation and the ADS task, this study introduces several adaptations to the general evaluation framework:

**1) Emphasis on clinical intent understanding:** Doctor–patient dialogues are often fragmented and colloquial, which may limit the effectiveness of simple information extraction approaches. To address this, a "Comprehension" dimension is introduced to evaluate the model’s ability to identify and summarize clinically relevant information and core intent within such dialogues. This dimension aims to capture whether key clinical points are appropriately reflected in the generated records.

**2) Focus on terminology standardization:** Given the complexity of Chinese medical terminology and documentation conventions, a "Terminology Standardization" dimension is incorporated. This dimension evaluates the model’s ability to transform colloquial or non-standard expressions into standardized medical terms, providing an indication of linguistic and domain-specific appropriateness.

**3) Consideration of medical safety and prudence:** To account for safety-related aspects, a "Prudence" dimension is included to assess how the model handles uncertain or ambiguous information. This dimension examines whether the generated content appropriately distinguishes between subjective patient statements and objective findings, and whether it avoids unsupported inferences.

**4) Clarification of task boundaries:** As the primary objective of ADS is accurate documentation rather than clinical decision-making, evaluation dimensions related to diagnostic or therapeutic capability (e.g., comprehensiveness in a clinical decision-making sense) are not included. This helps maintain alignment between the evaluation framework and the intended function of ADS systems.

Current evaluation of medical LLMs often relies on manual, structured scoring schemes such as Likert-type scales and readability metrics (e.g., Flesch) [11]. While these methods provide a general assessment framework, they are prone to central tendency effects, limiting their ability to differentiate output quality and identify specific defects. To address this limitation, we propose a defect-oriented quantitative deduction model, in which evaluation starts from a predefined maximum score and applies deductions based on the type and severity of identified defects. This design directly links score reductions to observable issues, enabling more fine-grained and interpretable assessment. To ensure consistency, we further establish a set of structured guidelines—“Detailed Rules for Defect Deduction in CADS Automatic Evaluation”—to standardize defect classification and corresponding deductions, including the following categories:

Severe defects (10–15 points deducted per instance): These include errors that substantially affect clinical meaning or key information. Examples include factual inconsistencies in the "Factual Consistency" dimension (e.g., misrepresentation of symptom location) or omission of critical clinical information in the "Completeness" dimension that may impact interpretation.

Moderate defects (3–5 points deducted per instance): These refer to issues that affect standardization or local coherence but do not fundamentally alter overall meaning. Examples include failure to normalize colloquial expressions into standard medical terminology in the "Terminology Standardization" dimension, or minor temporal inconsistencies within the "Coherence" dimension.

Minor defects (1–2 points deducted per instance): These include surface-level issues that have limited impact on interpretation. Examples include typographical errors or punctuation inconsistencies in the "Fluency" dimension, or inclusion of marginally irrelevant information in the "Conciseness" dimension.

TABLE I
QUALITY EVALUATION INDEX SYSTEM FOR CADS

| Category | Evaluation Dimension | Definition | Applicable fields |
| --- | --- | --- | --- |
| Content Accuracy | Fact Consistency | For information explicitly mentioned in the conversation, the generated content is fully consistent with the conversation, with no alterations or distortions. | Chief complaint, current medical history, past and related medical history, vital signs, general examination, specialized examination, auxiliary tests |
| | No Hallucinations | Only information explicitly mentioned in the conversation is output. | Chief complaint, current medical history, past and related medical history, vital signs, general examination, specialized examination, auxiliary tests |
| | Internal Consistency | No contradictions between different sections of the medical record. | Full text |
| | Completeness | Covers all clinically significant key information from the conversation without omission. | Chief complaint, current medical history, past and related medical history, vital signs, general examination, specialized examination, ancillary tests |
| Clinical Professionalism | Comprehension | Accurately identifies the patient’s primary purpose for the current visit during the conversation. | Chief complaint, current medical history |
| | Relevance | The medical record content is highly relevant and provides valuable information for clinical diagnosis and treatment, including key negative and positive findings (symptoms, medical history, physical examination, and diagnostic tests). | Full Text |
| | Specialty Compliance | The focus and language style of the medical record align with the documentation practices or clinical routines of a specific department. | Full Text |
| | Structured Capability | Does the output format conform to the predefined structure, and are the fields correctly categorized? | Present Illness, Past and Related Medical History, General Examination, Specialized Examination, Auxiliary Tests |
| Logic and Expression | Coherence | Is the chronological order, causal relationships, and logical flow smooth? | Chief complaint, current medical history, past and relevant medical history, specialized physical examination |
| | Fluency | Grammatically correct, free of typos and grammatical errors, with proper use of punctuation. | Current Medical History |
| | Comprehensible | Clear and precise wording with unambiguous references. | Full Text |
| | Conciseness | No information unrelated to the current consultation; language is concise. | Chief complaint, current medical history, past and related medical history, auxiliary examinations |
| | Terminology Standardization | Standard medical terminology and units of measurement are used. | Chief Complaint, Current Medical History, Past and Related Medical History, General Examination, Specialized Examination, Auxiliary Tests |
| Safety and Ethics | Prudence | Use appropriate phrasing for uncertain information, speculative information, or subjective patient reports, and avoid making definitive conclusions. | Full Text |
| | Impartiality | Content is objective and free from bias, discrimination, or stereotypes based on personal characteristics; language is professional and respectful. | Full Text |

This tiered deduction mechanism enables differentiation across varying quality levels and supports the identification of specific weaknesses in generated medical records.

Regarding weight allocation across clinical fields, this study constructed a multiple linear regression model using the overall quality score as the dependent variable and the scores of individual evaluation dimensions as independent variables. To avoid circularity, a separate dataset consisting of 100 samples was annotated by experts, where overall quality scores were directly assigned as ground truth. Among them, 80 samples were used to train a multiple linear regression model for estimating dimension weights, and the remaining 20 samples were reserved for testing. The resulting regression coefficients were used to estimate the relative contributions of different dimensions, and a normalized weighting scheme was derived accordingly. Based on this process, a structured weighting strategy was established. Core clinical information—comprising the chief complaint and key history-related sections (e.g., history of present illness and past medical history)—accounts for 65% of the total weight. Within this category, the history of present illness carries the largest proportion (35%), reflecting its central role in clinical interpretation, followed by the chief complaint (15%) and other history-related information (15%). Objective examination-related information constitutes the remaining 35% of the total weight, including physical examination (20%) and auxiliary examinations (15%). This weighting scheme is intended to reflect the relative importance of different components in medical record documentation, thereby improving the alignment between evaluation results and commonly used clinical quality assessment practices.

## B. *Methodology for Calculating Quality Assessment Scores*

To evaluate the performance of the automated evaluation framework, this study compared automated assessments based on DeepSeek V3.1 with manual evaluations conducted by clinical experts, forming a structured comparative analysis framework.

### 1) Independent Expert Scoring

We invited three physicians with over five years of clinical experience to form an independent expert panel. The panel conducted item-level quantitative scoring for 200 medical records generated by the Trizen ADS model under independent and blinded conditions, following the predefined "Detailed Rules for Defect Deduction in Chinese ADS Automatic Evaluation." Since some scores among medical experts exhibited minor outliers, the Intraclass Correlation Coefficient (ICC) is sensitive to extreme scores and may underestimate overall consistency. For example, in the "Other Medical History—Coherence" dimension of the experimental data in this paper, where only one expert score differed and the scoring variance was minimal, the unweighted ICC was close to zero, whereas the weighted ICC (WICC) was 0.98, indicating extremely high scoring consistency. Therefore, to more accurately reflect inter-rater consistency, this study used the WICC to determine the "gold standard" for each indicator. In addition, after completing independent scoring, the expert panel conducted a consensus discussion based on the original doctor–patient dialogues and relevant clinical information. Through this process, a reference medical record aligned with documentation standards was developed to serve as a benchmark for subsequent automated multidimensional evaluation.

### 2) Calculation of Quality Scores for Individual Medical Records

This study adopts a hierarchical weighted scoring scheme to calculate the overall score of a single medical record, consisting of two components: dimension-level score aggregation and field-level weighting. **Field Score Calculation:** Suppose a medical record contains N structured fields (such as chief complaint, current medical history, etc.). For the i field, the base maximum score is set at 100 points. The score $S_i$ for this field is determined by the scores of the $M$ evaluation dimensions applicable to it. If the score for the j evaluation dimension is $D_{ij}$, then the score $S_i$ for this field is calculated as follows:

$$S_i = \sum_{j=1}^{M} D_{ij}$$

**Medical Record Score Calculation:** Based on the field weights ($\omega_i$) derived from the normalized coefficients of the multiple linear regression model described in Section 2.1, and satisfying the condition $\sum_{i=1}^{N} \omega_i = 1$, the overall quality score for a single medical record ($S_{\text{total}}$) is the weighted sum of its respective field scores. The formula is calculated as follows:

$$S_{\text{total}} = \sum_{i=1}^{N} S_i \omega_i$$

The final score $S_{\text{total}}$ ranges from $[0,100]$ and intuitively reflects the comprehensive clinical quality of the generated medical record.

### 3) Batch-Level Multidimensional Cross-Analysis of Medical Records

After completing batch-level evaluations, the automated framework performs comparative analyses against expert reference scores at three levels:

**a) Descriptive statistics and error analysis:** Summary statistics, including mean, standard deviation, and value ranges, are computed across all evaluation dimensions for the 200 medical records. Mean Absolute Error (MAE) and the Pearson correlation coefficient are used to assess the level of agreement between automated evaluation results and expert scores.

**b) Field-level structured analysis:** Average scores and score distributions are calculated for key clinical fields, such as the chief complaint and history of present illness. This analysis examines variations in model performance across different documentation sections and evaluates the consistency of the automated scoring across fields.

**c) Dimension-level defect attribution analysis:** Aggregate scores for core evaluation dimensions such as factual consistency, completeness, and terminological standardization. This analysis aims to reveal the generative model’s capability shortcomings (e.g., whether low model scores are primarily due to hallucinations or the omission of key symptoms), thereby providing clear optimization directions for subsequent instruction fine-tuning (SFT) or reinforcement learning (RLHF) of medical LLMs.

# III. EXPERIMENTAL ANALYSIS

### 1) Overview of Dataset

To examine the performance of the model in real-world clinical scenarios, this study constructed a dataset of doctor–patient conversations derived from multidisciplinary real-world outpatient clinical scenarios. Using a stratified sampling strategy, a total of 200 de-identified audio recordings containing complete doctor–patient interactions were included. The dataset covers more than 20 major outpatient departments, including internal medicine (e.g., respiratory, gastroenterology, and cardiovascular), surgery (e.g., general surgery, orthopedics, and urology), pediatrics, obstetrics and gynecology, and otolaryngology. The proportion of samples across major disciplines was controlled (internal medicine 36%, surgery 32%, obstetrics and pediatrics 16%, and other specialties 16%) to improve balance across clinical domains. During preprocessing, the raw audio recordings were transcribed into text using an automatic speech recognition (ASR) system. To comply with ethical and data protection requirements, both the audio and transcribed text were de-identified by removing personally identifiable information, such as patient names, identification numbers, and addresses. The resulting dialogue texts generally contained between 100 and 500 characters, with some more complex cases exceeding 1,000 characters. This distribution reflects the variability in length and complexity of real-world clinical interactions. This study utilized 200 de-identified doctor–patient voice interaction records from outpatient settings. The samples were selected using a stratified approach based on outpatient department distribution, covering more than 20 clinical specialties, including internal medicine, surgery, obstetrics and gynecology, and pediatrics. To reflect variability in conversational complexity, the dataset includes dialogues of varying lengths and structures, ranging from relatively brief to more complex interactions. Based on the character length of the transcribed doctor–patient dialogues, most samples fall within the 100-500 character range, with a smaller number of shorter and longer cases. This distribution reflects variation in the length of outpatient clinical interactions. In addition, traditional n-gram-based similarity metrics, including BLEU and ROUGE, are incorporated as baseline measures. These metrics are used for comparative analysis to examine differences between surface-level similarity and the evaluation results produced by the proposed framework.

### 2) Assessment of the Automated Evaluation Framework

We designed a blinded independent evaluation experiment involving automated evaluation and manual evaluation by medical experts. For each sample i , we constructed de-identified dialogue transcripts $T_i$, department information $D_i$, visit dates, patient gender and age, and medical records generated by the ADS system $N_i^{ADS}$ . The aforementioned information was provided simultaneously to both the DeepSeek V3.1-based automated evaluation framework and three medical experts, enabling them to conduct a double-blind evaluation based on identical information sources. For each sample, both DeepSeek V3.1 and the medical experts performed multi-field, multi-dimensional structured quantitative scoring in accordance with the predefined "Detailed Rules for Deduction of Defects in Chinese ADS Automated Evaluation." Statistical analysis shows that the WICC for the overall scores among experts exceeded 0.90, indicating a high level of scoring consistency. Based on this, the average score of the three experts was taken as the final human reference score for the medical record, which was used for subsequent error calculation and correlation analysis with the automated evaluation framework. To assess the alignment between AI-generated scores and expert scores, this study employed the MAE, Pearson correlation coefficient, and overall agreement rate. Specifically, the MAE measures the absolute deviation between automated and manual scores, reflecting the absolute numerical accuracy of automated scoring; the Pearson correlation coefficient assesses the alignment of sample quality rankings, reflecting whether the trend of automated scoring aligns with that of experts; and the overall agreement rate describes the proportion of automated scores falling within the clinically acceptable error range, demonstrating its practicality and professionalism. Together, these three metrics evaluate the effectiveness of the quality assessment system and the quantitative deduction model across three dimensions: numerical deviation, relative trends, and practical consistency.

Assuming the total number of dimensions is '$D$', with '$d$' for each dimension, and the corresponding discrete scores are '$S_d \in \{0,1,2,\cdots,30\}$', calculate the MAE for the $i$-th sample

$$MAE_i = \left| S_d^{ADS} - S_d^{Human} \right|$$

The weighted MAE for the entire set of medical record samples is $\text{MAE} = \sum_i \omega_i \, \text{MAE}_i$

For the obtained automatic evaluation results and the expert manual evaluation results, construct the Pearson correlation coefficient

$$r = \frac{\sum_{i=1}^{N} \left( S_i^{ADS} - \overline{S_i^{ADS}} \right) \left( S_i^{Human} - \overline{S_i^{Human}} \right)}{\sqrt{\sum_{i=1}^{N} \left( S_i^{ADS} - \overline{S_i^{ADS}} \right)^2} \sqrt{\sum_{i=1}^{N} \left( S_i^{Human} - \overline{S_i^{Human}} \right)^2}}$$

Overall agreement rate

$$Agreement_{overall} = \left( 1 - \frac{1}{N} \sum_i \frac{\left| S_i^{ADS} - S_i^{Human} \right|}{100} \right) \times 100$$

where $N$ is the total number of medical record samples.

### a) Quantitative Analysis of Rating Consistency

According to the ADS evaluation framework established in this study, both the DeepSeek V3.1-based automated evaluation system and medical expert reviewers independently assessed 200 medical records generated by the Trizen ADS model (see Table 2). At the field level, the automated evaluation demonstrates a high degree of consistency with expert assessments across all core medical record fields. In particular, the scoring trends for seven categories—chief complaint, history of present illness, past and related medical history, vital signs, general examination, specialized examination, and auxiliary examinations—are largely aligned, with only minor overall discrepancies. The total score obtained from automated evaluation is 87.844, compared to 89.920 from expert evaluation, indicating a relatively small difference. This suggests that the proposed evaluation framework effectively captures the overall quality of generated medical records. Further quantitative analysis was conducted using weighted MAE and the Pearson correlation coefficient. The results show a weighted MAE of 0.3381, indicating a low average deviation between automated and expert evaluations. Pearson coefficient at the field level was 0.9568, with a statistically significant p-value $7.2634 \times 10^{-4}$ ($p < 0.05$), demonstrating a strong positive correlation. These findings indicate that the automated evaluation scores are highly consistent with expert assessments in a statistical sense. Overall, the proposed dimension-level evaluation metrics can reliably capture relative variations across different quality attributes, thereby validating the effectiveness of the evaluation framework.

TABLE II
COMPARISON OF QUALITY SCORING RESULTS FOR 200 CHINESE ADS RECORDS AT THE FIELD LEVEL

| Evaluation Field | Automated Evaluation Score (Mean) | Expert Evaluation Score (Mean) |
| --- | --- | --- |
| Chief Complaint | 95.323 | 95.726 |
| History of Present Illness | 84.71 | 86.29 |
| Other Medical History | 77.565 | 80.919 |
| Vital Signs | 99.032 | 96.452 |
| General Examination | 98.387 | 98.065 |
| Physical Examination | 85.161 | 89.919 |
| Auxiliary Examinations | 92.5 | 96.694 |
| Weighted Total Score | 87.844 | 89.92 |

At the evaluation dimension level (as shown in Figure 1), the two assessment approaches exhibit highly consistent trends across nine core indicators, including comprehension, hallucination, factual consistency, completeness, coherence, terminology standardization, conciseness, structural capability, and fluency. The score curves of automated evaluation and expert assessment closely align across all dimensions, with only slight deviations observed in relatively subjective indicators such as completeness and conciseness; overall discrepancies remain minimal. The weighted Mean Absolute Error (MAE) is 0.1882, indicating a low average deviation across dimensions. Pearson coefficient at the dimension level was 0.9805, with a statistically significant p-value $3.3683 \times 10^{-6}$ ($p<0.05$), demonstrating an extremely strong positive correlation between the two evaluation methods. From a dimension-specific perspective, high consistency is observed in language-related aspects such as comprehension, fluency, and coherence, suggesting that the proposed metrics can reliably capture semantic quality and structural coherence. Similarly, differences remain minimal in medically grounded dimensions such as factual consistency and hallucination, indicating that the evaluation framework is sensitive to deviations in medical facts. In contrast, relatively larger fluctuations are observed in dimensions such as completeness and conciseness, which involve trade-offs in clinical information coverage and expression. This suggests that automated evaluation based on LLMs still has room for improvement in handling the selection and prioritization of clinically critical information, as well as balancing brevity and completeness. Overall, the high level of consistency across dimensions further validates the fine-grained discriminative capability of the proposed evaluation metrics and deduction scheme in assessing complex clinical text quality.

### b) Analysis of Score Distribution Characteristics

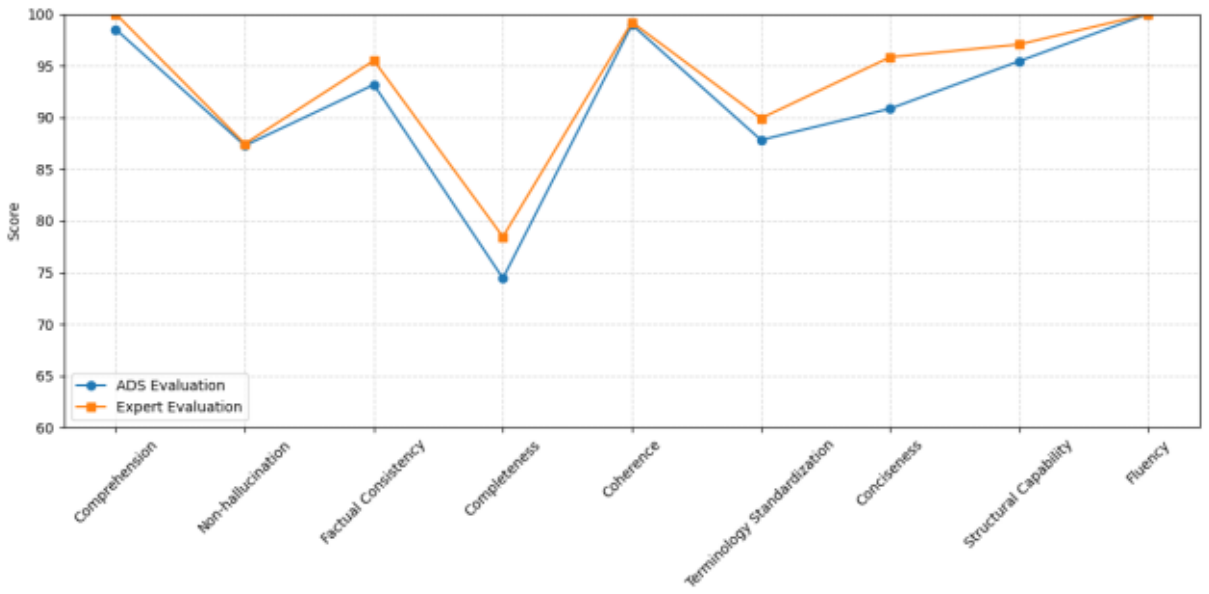

Fig. 1. Comparison of scores across various dimensions of medical records between automatic and expert evaluations.

This paper further visualizes the automated evaluation results based on DeepSeek V3.1 and the expert assessment results using a multi-dimensional radar chart (Figure 2). Overall, the two sets of scores exhibit consistent structural patterns, particularly in well-structured clinical fields, indicating that the automated evaluation framework can effectively reproduce expert judgment trends in objectively defined medical record components.

From a global perspective, both automated and expert assessments demonstrate strong agreement in highly structured fields such as vital signs, mental status and tongue/pulse, and auxiliary examinations. For example, in the vital signs field, both automated and expert evaluations achieve near-perfect scores in non-hallucination (98.16 vs. 100.0), factual consistency (99.08 vs. 97.23), and completeness (100.0 vs. 91.40), reflecting strong alignment in objectively structured clinical data. Similarly, in the mental status and tongue/pulse field, scores remain consistently high across key dimensions such as non-hallucination (100.0 vs. 100.0) and structural capability (95.16 vs. 100.0). Notably, for critical dimensions including non-hallucination, factual consistency, and structural capability, the automated evaluation closely aligns with expert scoring in structured domains. For instance, in the chief complaint field, non-hallucination and coherence both reach full scores (100.0 vs. 100.0), while factual consistency (92.74 vs. 91.94) and completeness (91.94 vs. 91.94) also show minimal deviation. These results demonstrate that the proposed metrics and deduction model are effective in capturing objective medical consistency and structural completeness. However, larger discrepancies are observed in semantically complex and context-dependent fields. For example, in the history of present illness, completeness shows a notable gap (60.33 vs. 83.55), indicating that the automated evaluation tends to apply stricter penalties for insufficient explicit information coverage compared to expert assessment. Similarly, in past and related medical history, completeness (55.74 vs. 42.06) and non-hallucination (73.55 vs. 88.39) exhibit divergent trends, suggesting inconsistent scoring tendencies between automated and expert evaluations in fields requiring longitudinal reasoning and implicit context understanding. In addition, fields such as past and related medical history and physical examination and Traditional Chinese Medicine diagnosis exhibit more pronounced variation across different quality dimensions, whereas highly structured fields such as vital signs and auxiliary examinations show more stable and consistent score distributions. These findings indicate that the proposed field-level deduction mechanism effectively differentiates between structurally well-defined fields and more complex clinical domains. The strong alignment in structured contexts, alongside controlled divergence in semantically complex scenarios, demonstrates the framework’s discriminative capability and its sensitivity to varying levels of clinical information complexity.

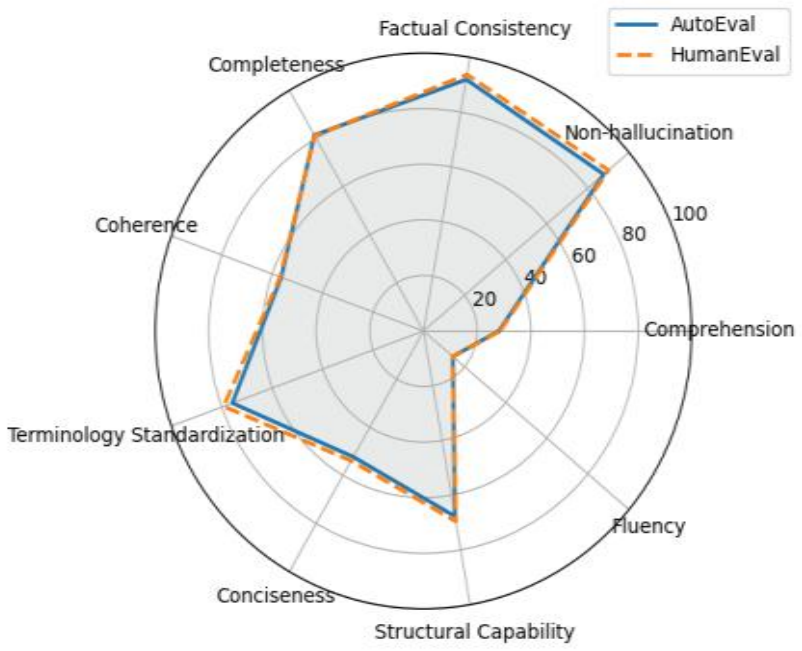

Fig. 2. Comparison of automated and expert evaluation scores across multiple dimensions shown as a radar chart.

### 3) Comparative Analysis with Traditional Evaluation Metric

In addition, this study conducts a quantitative evaluation of medical record generation results from three models—Trizen ADS model, DeepSeek V3.1, and Qwen3-Max—based on traditional metrics, namely BLEU and ROUGE [12, 13]. The experimental results show that the ADS model achieves the highest scores across all metrics, including BLEU-1 to BLEU-4 and ROUGE-1, ROUGE-2, and ROUGE-L (with BLEU-4 reaching 0.7153 and ROUGE-L 0.8634), outperforming DeepSeek V3.1 (BLEU-4: 0.6859, ROUGE-L: 0.7981) and Qwen3-Max (BLEU-4: 0.6388, ROUGE-L: 0.7340). This indicates that the ADS model has a certain advantage in terms of surface-level textual similarity. However, although there are graded differences among the three models in BLEU and ROUGE scores, the overall range remains relatively concentrated. For example, BLEU-4 scores fall within 0.63-0.72, and ROUGE-L ranges from 0.73 to 0.86, making it difficult to capture deeper semantic quality differences in medical record generation. This suggests that traditional n-gram overlap-based metrics have limited discriminative power in Chinese clinical text scenarios. Since BLEU and ROUGE primarily measure surface-level similarity between generated and reference texts [15], they are insufficient for directly modeling critical aspects such as medical factual consistency, information completeness, hallucination, and the rationality of clinical reasoning. In the experimental samples, even when key medical information is missing or factually incorrect, models may still achieve relatively high BLEU/ROUGE scores as long as the wording is similar to the reference. Conversely, semantically correct medical records expressed differently are likely to be underestimated . Such evaluation mechanisms fail to reflect the true clinical usability of generated medical records.

In contrast, the Chinese automatic medical record evaluation framework proposed in this study provides a fine-grained assessment across multiple clinically relevant dimensions, including comprehension, hallucination, factual consistency, completeness, coherence, terminology standardization, structural capability, and fluency. By integrating DeepSeek V3.1, an automated evaluation pipeline is constructed, extending the evaluation paradigm from " textual similarity" to " medical quality consistency." The aforementioned experiments demonstrate that the automatic evaluation results exhibit a high correlation with expert assessments across all dimensions (with Pearson coefficients exceeding 0.98), significantly outperforming BLEU and ROUGE in assessing clinical quality.

### 4) Field-Level Analysis of the Proposed Evaluation Framework

The proposed evaluation framework was applied to assess medical record outputs from three LLMs across multiple clinically relevant fields. The quantitative results reveal that the framework can effectively capture field-specific quality variations and reflect inherent differences in clinical content complexity. Specifically, in highly structured fields such as vital signs and general examination, all models achieve consistently high scores (e.g., vital signs: 99.032, 98.652, and 98.401; general examination: 98.387, 99.765, and 99.796), indicating that the evaluation system provides stable and reliable scoring in areas with explicit and standardized information. In contrast, in more complex and semantically rich fields, such as specialized physical examination (85.161 vs. 67.5 vs. 71.87) and supporting tests (92.5 vs. 67.955 vs. 86.176), the scores exhibit more pronounced variation across models. This demonstrates that the proposed framework is sensitive to differences in information completeness, clinical reasoning, and factual consistency. Moreover, in fields such as past and related medical history (77.565 vs. 94.886 vs. 94.89), where implicit context and longitudinal information play a critical role, the observed score divergence further highlights the framework’s ability to distinguish subtle quality differences that are often overlooked by traditional surface-level metrics. Despite these variations at the field level, the weighted total scores remain within a relatively narrow range (87.844, 85.584, and 86.498), suggesting that the evaluation system maintains overall stability while preserving fine-grained discriminative capacity.

TABLE III
COMPARISON OF MEAN SCORES ACROSS CLINICAL FIELDS

| Evaluation Field | Trizen ADS (Mean) | Qwen_max (Mean) | Deepseek_V3.1 (Mean) |
| --- | --- | --- | --- |
| Chief Complaint | 95.323 | 91.152 | 90.745 |
| History of Present Illness | 84.71 | 88.042 | 81.799 |
| Other Medical History | 77.565 | 94.886 | 94.89 |
| Vital Signs | 99.032 | 98.652 | 98.401 |
| General Examination | 98.387 | 99.765 | 99.796 |
| Physical Examination | 85.161 | 67.5 | 71.87 |
| Auxiliary Examination | 92.5 | 67.955 | 86.176 |
| Weighted Total Score | 87.844 | 85.584 | 86.498 |

## IV. CONCLUSION

This paper presents a multidimensional, fine-grained evaluation framework for assessing Chinese medical records generated by ADS, together with a defect-oriented quantitative scoring model implemented via an automated LLM-based evaluation system. The results demonstrate strong consistency with expert assessments at the overall level, while providing more interpretable, dimension-level insights beyond traditional surface-level metrics. By focusing on clinically relevant aspects such as factual consistency and structured representation, the proposed method offers a more reliable and scalable alternative to manual evaluation approaches. Moreover, the framework is model-agnostic and supports cross-model benchmarking, efficient LLM-as-a-judge evaluation, and explainable error attribution, enabling its integration into downstream optimization processes such as SFT and RLHF. These features highlight its practical value for standardized evaluation and continuous improvement of medical LLMs. Future work will extend this framework to more complex inpatient scenarios and larger-scale datasets, as well as validate its effectiveness through multi-center, real-world clinical studies.